\PassOptionsToPackage{table}{xcolor}
\documentclass[iicol,sn-basic,pdflatex]{sn-jnl}
\usepackage{amsmath,amsfonts,amssymb}
\usepackage{graphicx}
\usepackage{array,tabularx,booktabs,multirow,makecell}
\usepackage{textcomp}
\usepackage{pifont}
\usepackage{xcolor}
\usepackage{url}
\usepackage{verbatim}
\usepackage{etoolbox}
\usepackage{microtype}
\hypersetup{colorlinks=true,linkcolor=blue,citecolor=blue,urlcolor=blue,
  pdftitle={A3-Nav: Hierarchical Active Perception for Training-Free Aerial Object-Goal Navigation},
  pdfauthor={Chen Zhang, Runmin Cong, Boyu Zhou, Zilong Zhao, Huihui Bai, Cong Zhang, Wei Zhang, Sam Kwong}}
\definecolor{headerbg}{HTML}{278F89}
\definecolor{contentbg}{HTML}{E8F7F7}
\definecolor{lightblue}{HTML}{DCF0FF}
\begin{document}
\title[A$^{3}$-Nav]{A$^{3}$-Nav: Hierarchical Active Perception for Training-Free Aerial Object-Goal Navigation}
\author[1,2]{\fnm{Chen} \sur{Zhang}}
\author*[1,2]{\fnm{Runmin} \sur{Cong}}
\email{rmcong@sdu.edu.cn}
\author[3]{\fnm{Boyu} \sur{Zhou}}
\author[1,2]{\fnm{Zilong} \sur{Zhao}}
\author[4]{\fnm{Huihui} \sur{Bai}}
\author[1,2]{\fnm{Cong} \sur{Zhang}}
\author[1,2]{\fnm{Wei} \sur{Zhang}}
\author[5]{\fnm{Sam} \sur{Kwong}}
\affil[1]{\orgdiv{School of Control Science and Engineering}, \orgname{Shandong University}}
\affil[2]{\orgdiv{Key Laboratory of Machine Intelligence and System Control}, \orgname{Ministry of Education}}
\affil[3]{\orgdiv{Department of Mechanical and Energy Engineering}, \orgname{Southern University of Science and Technology}}
\affil[4]{\orgdiv{Institute of Information Science}, \orgname{Beijing Jiaotong University}}
\affil[5]{\orgdiv{School of Data Science}, \orgname{Lingnan University}}

\abstract{Aerial object-goal navigation requires unmanned aerial vehicles (UAVs) to autonomously locate and approach specified targets based on semantic descriptions in unknown 3D environments. Although existing methods have sought to improve goal-directed exploration, they still follow a passive perception paradigm of observe--reason--act. However, complex aerial navigation environments often involve variations in target viewpoint, occlusions, and visually similar distractors, making it difficult for UAVs to acquire sufficient visual evidence for reliable decision-making. To address these challenges, we propose A$^{3}$-Nav, a training-free framework that integrates hierarchical active perception with a coordinated dual-memory mechanism. The framework selectively acquires additional evidence through three complementary mechanisms: Active View Optimization improves environmental visibility during exploration; Active Candidate Disambiguation distinguishes potential targets from visually similar distractors; and Active Task Verification validates target identity and arrival status before termination. In addition, the coordinated dual-memory mechanism retains recent observations, navigation intent, and execution feedback alongside persistent exploration history and candidate evidence, supporting consistent decisions throughout navigation. Experiments on the UAV-ON aerial object-goal navigation benchmark show that, without task-specific training, A$^{3}$-Nav achieves the highest overall success rate and oracle success rate among the evaluated training-based and training-free baselines, while maintaining competitive path efficiency.}


\maketitle

\section{Introduction}
Unmanned aerial vehicles (UAVs), with their flexible 3D maneuverability and wide field of view, have shown great potential in applications such as search and rescue~\citep{qi2024minimizing}, environmental monitoring~\citep{liu2022uav}, and infrastructure inspection~\citep{yang2025det}. In recent years, the development of Large Language Models (LLMs)~\citep{brown2020language, yang2025qwen3} and Vision-Language Models (VLMs)~\citep{bai2025qwen3vl, radford2021learning} has significantly enhanced models' capabilities in open-vocabulary recognition, cross-modal semantic understanding, and long-horizon reasoning, providing an important technological foundation for aerial embodied intelligence. Aerial object-goal navigation (Aerial ObjectNav) is a key task in aerial embodied intelligence~\citep{xiao2025uav}. It aims to enable a UAV to autonomously explore an unknown and unstructured 3D environment, locate a target, and navigate toward it using only onboard visual observations and a given target category or brief target description, without relying on external signals such as GPS or a global map. 
Unlike instruction-following Aerial Vision-and-Language Navigation (AVLN) along predefined flight trajectories~\citep{liu2023aerialvln, gao2026openfly}, Aerial ObjectNav requires agents to translate high-level goals into actionable navigation decisions without explicit route guidance, leading to substantial uncertainty about where to explore. Moreover, compared with ground-based ObjectNav~\citep{chaplot2020object, yokoyama2024vlfm}, the greater spatial freedom of aerial environments expands the search space, while pronounced variations in viewpoint and apparent object scale further increase the difficulty of the task.

\begin{figure}[tbp]
\centering
\includegraphics[width=\linewidth]{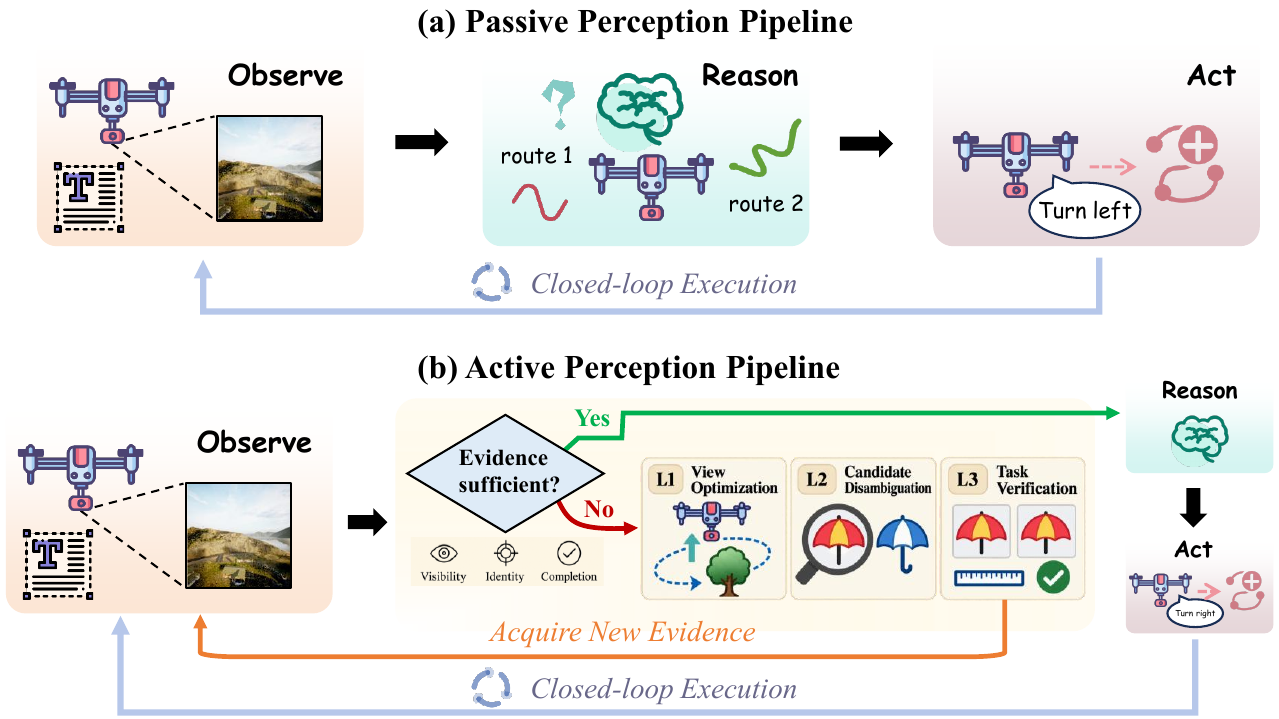}
\caption{Comparison of passive and active perception for aerial object-goal navigation. (a) Passive perception follows an observe--reason--act loop. (b) Active perception additionally assesses whether the available evidence is sufficient and selectively invokes view optimization, candidate disambiguation, or task verification to acquire further evidence before making a navigation decision.}
\label{fig1}
\end{figure}

To improve UAV exploration, existing methods map target relevance and observation coverage in 3D~\citep{zhang2026apex}, train a dedicated exploration policy with depth cues~\citep{yan2026aion}, or prioritize frontier visits based on target relevance and travel cost~\citep{chen2026airhunt}. These advances help agents explore promising regions and approach potential targets. However, they typically follow a passive observe--reason--act paradigm, as illustrated in Fig.~\ref{fig1} (a), where agents reason over current observations and execute navigation actions without assessing whether the available visual evidence supports reliable decisions. Consequently, agents may prematurely dismiss promising regions or pursue misleading cues based on incomplete or ambiguous observations. This motivates a flexible and adaptive active perception paradigm that identifies missing evidence and acquires additional observations accordingly.

\begin{figure*}[tp]
\centering
\includegraphics[width=1.0\textwidth]{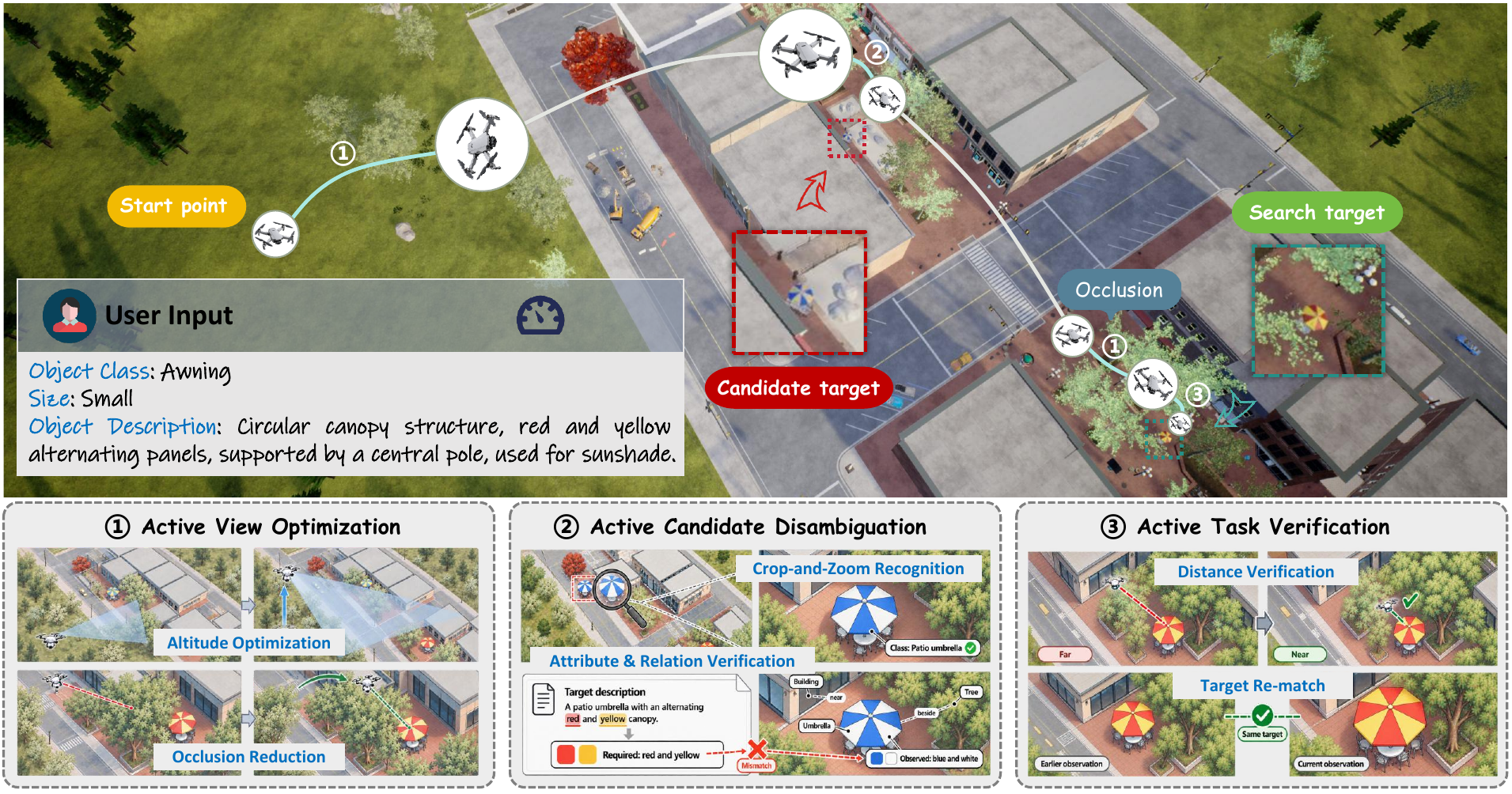}
\caption{Overview of the three-level active perception framework. Given a target specification comprising its category, size, and description, the UAV searches for the target through three complementary mechanisms: \textbf{(1) Active view optimization} adjusts flight altitude to expand visual coverage and changes viewpoints to reduce occlusion; \textbf{(2) Active candidate disambiguation} combines crop-and-zoom recognition with attribute and spatial-relation verification to distinguish the target from distractors; and \textbf{(3) Active task verification} checks proximity and matches the current observation with earlier target observations before stopping. The upper panel illustrates an example navigation trajectory, with numbered markers indicating where each mechanism is invoked; the lower panels detail the corresponding perception operations.}
\label{overview}
\end{figure*}

To this end, we propose a hierarchical active perception framework that treats observation acquisition as an integral part of navigation, selectively gathering additional evidence when the current view is insufficient to support reliable decisions. Specifically, as seen in Fig.~\ref{overview}, it encompasses three complementary levels corresponding to target discovery, target identification, and task verification throughout the entire navigation process: 
(1) {\textbf{Active View Optimization}}. Flight altitude affects both visual coverage and detail, making it difficult to balance global scene understanding with local target recognition. Occlusion can further conceal relevant regions or objects, increasing the risk of missed targets. This strategy therefore actively adjusts flight altitude and viewing direction during exploration according to scene structure and observation needs, acquiring more informative views to support scene understanding and target discovery.
(2) {\textbf{Active Candidate Disambiguation}}. Distant observations often lack clear local details and discriminative features, while visually similar distractors may partially match the target description, making candidates difficult to distinguish from initial observations alone. This strategy acquires high-resolution observations in response to candidate uncertainty and checks key features against individual target requirements to reject similar distractors and improve identification accuracy.
(3) {\textbf{Active Task Verification}}. Finding a candidate that matches the target description does not establish arrival at the target location. Errors in geometric distance estimation can lead to incorrect arrival judgments, while viewpoint changes and similar distractors can cause identity confusion. This strategy combines geometric distance estimation with matching against earlier target observations to actively verify whether the UAV has reached the intended target, reducing premature termination and unnecessary continued search.

In addition, Aerial ObjectNav requires UAVs to search large 3D environments, where previously observed regions and potential targets can move out of view. Memory helps retain this information to guide subsequent search and reduce redundant exploration. Existing methods encode navigation history in spatial-semantic maps~\citep{zhang2026apex}, hierarchical 3D representations~\citep{zhou2026memory}, or persistent and revisable target beliefs~\citep{xiao2026dual, yang2026skyagent}. Nevertheless, effective navigation requires information at different time scales. Recent observations and execution feedback support immediate decisions, while earlier exploration and candidate records guide revisits and prevent repeated inspection. Managing both introduces a trade-off: a limited history window may discard useful evidence, whereas processing the complete observation history increases redundancy and reasoning costs.
To address this trade-off, we introduce a coordinated dual-memory mechanism that combines short-term context with long-term exploration knowledge. Short-term memory retains recent observations, navigation intent, and execution feedback. Long-term memory stores exploration history, candidate locations, and verification outcomes for selective retrieval. Together, they support consistent target assessment and reduce redundant exploration and inspection.

Building on these designs, we propose \textbf{A$^{3}$-Nav}, a training-free framework that unifies hierarchical active perception with a coordinated dual-memory mechanism for Aerial ObjectNav. Despite requiring no task-specific training, A$^{3}$-Nav achieves the highest overall SR and OSR among the evaluated training-based and training-free baselines on UAV-ON, while maintaining competitive SPL. The main contributions are summarized as follows:
\begin{itemize}
    \item We propose A$^{3}$-Nav, a training-free active perception framework for aerial object-goal navigation that coordinates observation acquisition with navigation decisions according to the available visual evidence.
    \item We develop a hierarchical active perception strategy that improves visibility through viewpoint adjustment, resolves candidate ambiguity through detailed visual inspection, and verifies task completion through geometric proximity and historical identity consistency.
    \item We introduce a coordinated dual-memory mechanism that combines recent observation--action context with persistent exploration and candidate records, supporting decision continuity and reducing redundant exploration.
    \item We conduct extensive experiments on UAV-ON, demonstrating the effectiveness of A$^{3}$-Nav compared with representative training-free and training-based baselines.
\end{itemize}



\section{Related Work}
\subsection{Object Goal Navigation} 
Existing studies on object-goal navigation have predominantly focused on ground-based agents. Early methods~\citep{zhu2017target,yang2019visual, ramrakhya2022habitatweb} typically employed end-to-end reinforcement learning or imitation learning to directly predict navigation actions, but showed limited performance in long-horizon exploration and cross-scene generalization. To address these limitations, Active Neural SLAM~\citep{chaplot2020learning} jointly learned mapping, global exploration, and local control, establishing a fundamental framework for modular semantic navigation. Building upon this framework, SemExp~\citep{chaplot2020object} constructed an explicit top-down semantic map and exploited object--scene spatial priors to guide goal-directed exploration, becoming a representative approach to ground-based ObjectNav. PONI~\citep{ramakrishnan2022poni} subsequently learned potential functions for unexplored regions and target objects from offline semantic maps, enabling effective frontier selection without online interaction-based training. Recent research has further shifted toward open-vocabulary perception and dynamic scene modeling. OneMap~\citep{busch2025onemap} constructs real-time open-vocabulary maps for zero-shot multi-object navigation, while OpenIN~\citep{tang2025openin} employs dynamically updated scene graphs to support instance-level navigation toward displaced objects. More recently, CLUE~\citep{kim2026clue} adaptively integrates room- and object-level contextual cues for efficient exploration, whereas OVSegDT~\citep{zemskova2026ovsegdt} introduces an auxiliary target-segmentation objective to improve the generalization and safety of open-vocabulary navigation policies.

Aerial ObjectNav remains relatively underexplored compared with its ground-based counterpart. UAV-ON \citep{xiao2025uav} established a large-scale open-world benchmark in which UAVs locate semantically specified objects using onboard visual observations. Building upon this benchmark, APEX \citep{zhang2026apex} introduced interpretable 3D spatio-semantic maps and an asynchronous hierarchical architecture for efficient exploration and target grounding. OctMem-Agent \citep{zhou2026memory} further employed adaptive octree memory and instruction-guided querying to support scalable spatial memory and long-horizon exploration. However, existing aerial ObjectNav methods largely treat perception as a passive process, relying on currently available observations without explicitly adapting the sensing process to improve target observability. In contrast, we propose an active-perception framework that proactively acquires task-relevant visual information to reduce perceptual uncertainty and improve target-search efficiency.

\subsection{Aerial Vision-and-Language Navigation}
Aerial Vision-and-Language Navigation (AVLN) requires an aerial agent to follow detailed language instructions to reach a specified destination, with such instructions typically including route descriptions, geographic cues, or predefined waypoints.
Unlike ground-based VLN, AVLN operates in large-scale, unstructured 3D environments, posing additional challenges such as higher-degree-of-freedom motion, substantial viewpoint and scale variations, sparse or ambiguous landmarks, and stringent safety constraints. AerialVLN~\citep{liu2023aerialvln} first formalized this problem in large-scale outdoor environments, while CityNav~\citep{lee2025citynav} extended evaluation to real-world cities and introduced geographic semantic maps. To narrow the gap between simulation and deployment, TravelUAV~\citep{wang2025realistic} incorporated realistic flight dynamics and continuous trajectory control, whereas OpenFly~\citep{gao2026openfly} provided a scalable toolchain for constructing diverse aerial environments and navigation data. Building on these benchmarks, CityNavAgent~\citep{zhang2025citynavagent} reduced long-horizon complexity through hierarchical semantic planning and global memory. HETT~\citep{ding2026hett} adopted coarse-to-fine decision making with historical context, while LookasideVLN~\citep{ning2026lookasidevln} emphasized directional cues for spatial grounding. To connect semantic reasoning with executable flight, SkyVLN~\citep{li2025skyvln} integrated navigation with model-predictive control, AutoFly~\citep{sun2026autofly} learned an end-to-end vision-language-action policy, and See--Point--Fly~\citep{hu2025seepointfly} converted visual grounding into training-free 3D waypoints. Long-horizon reliability has also been improved through future-map imagination~\citep{liu2026airforesight}, memory-based state correction~\citep{tang2026neurokalman}, and video-based planning~\citep{huang2026navdreamer}. 

In this paper, we study Aerial ObjectNav, where the agent must actively search for and reach a target given only a category or short description, facing severe viewpoint variations and long-horizon exploration without explicit route guidance.

\subsection{Active Perception} 
Active perception enables embodied agents to select observations that reduce task-relevant uncertainty under partial observability. Early learning-based approaches~\citep{jayaraman2018learning} acquire informative views by optimizing observation completion, establishing a connection between exploratory actions and uncertainty reduction. In Vision-Language-Action (VLA), recent studies incorporate this principle into policy learning. ActiveUMI~\citep{zeng2025activeumi} learns egocentric observation behavior from human demonstrations, while ActiveVLA~\citep{liu2026activevla} combines task-relevant region localization with view selection and spatial zoom-in. SaPaVe~\citep{liu2026sapave} jointly learns camera control and manipulation through decoupled action spaces, supporting execution under changing viewpoints. In ground-based VLN, active exploration determines when and where to gather additional observations, using the acquired evidence and navigation memory to resolve ambiguity before action selection~\citep{wang2023active}. More recently, ProFocus identifies missing semantic information and performs targeted visual queries over panoramic observations, while selecting relevant historical contexts for navigation reasoning~\citep{xue2026profocus}. These approaches encompass both physical observation acquisition and selective inspection of available visual information. 

However, active perception remains underexplored in Aerial ObjectNav, where uncertainty persists across multiple stages of the task. Addressing this uncertainty through proactive observation is crucial for reliable target identification and successful navigation.

\begin{figure*}[tp]
\centering
\includegraphics[width=1.0\textwidth]{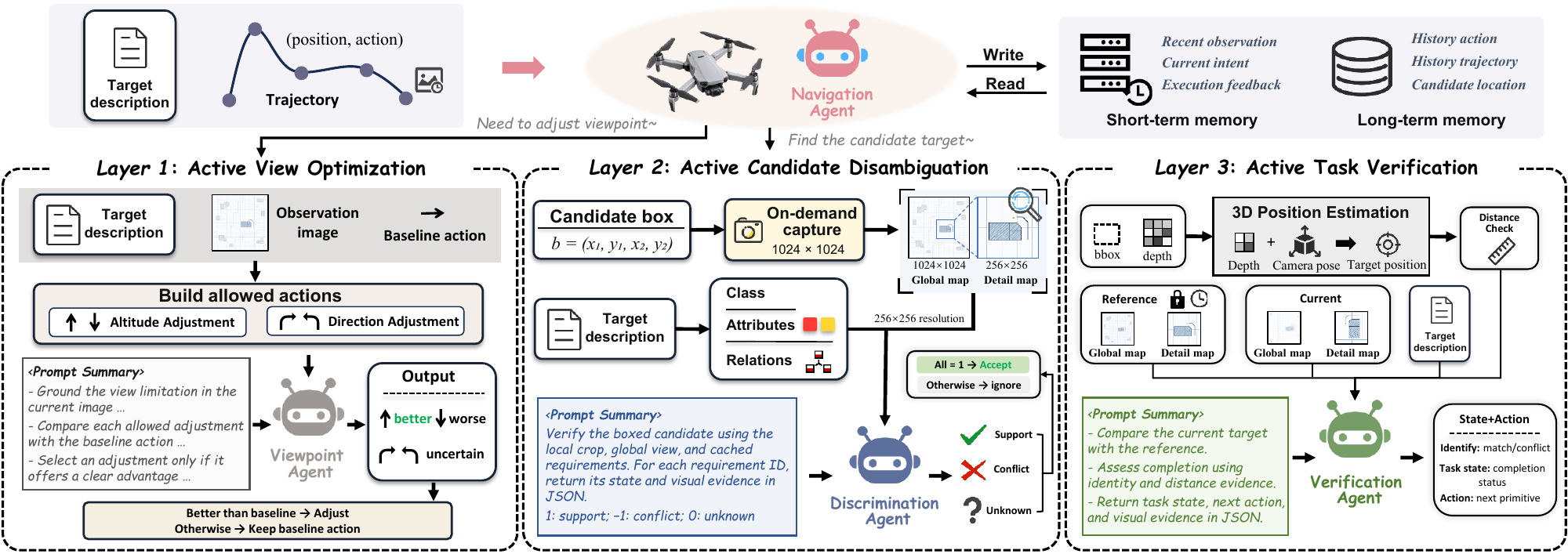}
\caption{Architecture and decision flow of A$^{3}$-Nav. The navigation agent interacts with short- and long-term memory and invokes perception modules according to the current task state. The viewpoint agent compares allowed adjustments with the baseline action and selects an adjustment only when it offers a clear advantage. The discrimination agent evaluates an on-demand candidate crop and global observation against cached target requirements, accepting the candidate only when all requirements are supported. The verification agent combines geometric distance evidence with reference--current observation matching to output the task state and next action, permitting termination only when identity and proximity checks succeed.}
\label{framework}
\end{figure*}
\section{Methodology}
\label{sec:overview}
We propose A$^{3}$-Nav, a training-free framework that combines a frozen vision--language model with a coordinated dual-memory mechanism for aerial object-goal navigation. Three active perception levels improve visibility, resolve candidate ambiguity, and verify target identity and arrival, coordinating observation acquisition with navigation decisions.
\subsection{Overview}
\textbf{Task Formulation.} 
Aerial Object Goal Navigation aims to enable a UAV to autonomously explore an unknown 3D environment and safely locate a target object specified by a semantic description. This task can be considered as sequential decision-making under partial observability. Given a semantic goal $g$ specifying the target category, approximate size, and instance-level description, a UAV starts from an initial position and searches for the corresponding object within the specified range. At timestep $t$, the agent receives egocentric RGB-D observations $\mathcal{O}_t=\{(I_t^v,D_t^v)\}_{v\in\mathcal{V}}$, where $\mathcal{V}$ is the set of camera views and \(I_t^v\) and \(D_t^v\) denote the RGB image and corresponding depth map, respectively. Conditioned on the semantic goal $g$ and the observation--action history $\mathcal{H}_t$, the policy $\pi(a_t\mid g,\mathcal{H}_t)$ selects either a motion primitive with a continuous magnitude or the $\mathrm{Stop}$ action. The UAV uses its onboard observations to identify the object that matches the goal and navigate to it efficiently, without access to a global map or the target location. An episode ends when the UAV issues $\mathrm{Stop}$, collides with an obstacle, or exhausts its action budget $T_{\max}$. The episode is successful if the UAV issues $\mathrm{Stop}$ within a Euclidean distance $\epsilon$ of the target and its trajectory is collision-free.

\textbf{A$^{3}$-Nav Framework.}
As illustrated in Fig.~\ref{framework}, we build on a general-purpose multimodal large model to develop a hierarchical, training-free active perception framework for aerial object goal navigation. The framework supports the UAV throughout navigation, helping it obtain more informative views of the scene, distinguish the target more reliably from other objects, and verify more accurately when the navigation goal has been reached. Its central insight is that observing a promising region, recognizing a plausible object, and confirming task completion require different forms of visual evidence. A broad view supports exploration but may conceal discriminative details, while rough candidate proposals alone cannot establish target identity or justify termination. Accordingly, our framework couples the semantic reasoning of a frozen vision--language model with deliberate observation acquisition, adapting what the agent observes to the evidence required for its next decision. This process is organized into three complementary levels. \textit{Active view optimization} addresses whether potential targets can be adequately observed through altitude adaptation and occlusion reduction. \textit{Active candidate disambiguation} addresses whether a plausible object satisfies the target description through local magnification and attribute--relation verification. \textit{Active task verification} addresses whether stopping is warranted through proximity assessment and cross-observation identity matching. These levels are invoked according to the current perceptual need, allowing visual inspection to recur throughout exploration and approach. In addition, the coordinated dual-memory mechanism connects these operations by retaining recent observations and execution feedback alongside exploration history and candidate evidence, supporting continuity in observation and navigation decisions.

\subsection{Active View Optimization}
\label{sec:active_visibility}
Active view optimization selectively adjusts the UAV's viewpoint when the current observation limits effective exploration. Given the current observation, target description, and navigation history, the navigation agent identifies a promising search region and returns a nominal action $a_t^{\mathrm{nav}}$ together with a review indicator $q_t\in\{0,1\}$ in a single inference call. View review is invoked when $q_t=1$ and no candidate has been accepted by candidate disambiguation. This separates navigation toward promising regions from the assessment of whether an alternative viewpoint would provide more useful visual evidence.

When review is requested, the controller constructs the available adjustment set:
\begin{equation}
\mathcal U_t=
\bigl(\mathcal U_t^h\cup\mathcal U^\psi\bigr)
\setminus\{a_t^{\mathrm{nav}}\},
\label{eq:view_candidates}
\end{equation}
where $\mathcal U_t^h$ contains the currently permitted ascent and descent actions, and $\mathcal U^\psi$ contains in-place yaw rotations.

The frozen VLM reviews these adjustments using the current front view, cached target requirements, retrieved memory, nominal action, and motion specifications. It first identifies observable limitations associated with object scale, foreground occlusion, or viewing direction. Target absence alone does not justify a viewpoint adjustment. For each available action $u$, the reviewer compares its expected visibility benefit with that of the nominal action and returns a judgment $c_t(u)\in\{\texttt{better},\texttt{worse},\texttt{uncertain}\}$, supported by a brief visual explanation. The nominal action therefore provides a common reference for deciding whether an intervention is warranted.

Only adjustments judged better than the nominal action are eligible for selection:
\begin{equation}
\mathcal B_t=
\{u\in\mathcal U_t:c_t(u)=\texttt{better}\}.
\label{eq:preferred_adjustments}
\end{equation}
The reviewer selects an action $\hat u_t$ in the same call. A valid response must assess each available adjustment exactly once, using a recognized judgment and nonempty supporting evidence. We set $\mathcal B_t=\varnothing$ when review is skipped or the response is invalid. The action proposed by this stage is
\begin{equation}
a_t^{\mathrm{L1}}=
\begin{cases}
\hat u_t, & \hat u_t\in\mathcal B_t,\\
a_t^{\mathrm{nav}}, & \text{otherwise}.
\end{cases}
\label{eq:view_intervention}
\end{equation}
This proposal subsequently passes through the controller's exploration and boundary constraints before execution.

When the previous observation is available, the reviewer also receives it together with the last executed action. Comparing successive views allows it to assess the observed effect of that action and inform the current comparison, without treating an expected improvement as an observed outcome. This feedback is incorporated into the review itself, so each L1 invocation requires only one additional VLM inference, with all model parameters kept frozen.

\subsection{Active Candidate Disambiguation}

Active candidate disambiguation resolves the uncertainty that remains after a potential target has been detected. During exploration, the navigation agent uses a low-resolution global observation $I_t^{G}\in\mathbb{R}^{256\times256\times3}$ to identify promising search regions and determine the general direction of exploration. Meanwhile, Grounding DINO \citep{liu2024groundingdino} provides fast candidate localization in a front view at each step, using the target category as its query. The resulting proposals require further assessment of their compatibility with the complete target description $g$. We perform this assessment through focused visual inspection guided by a fixed set of target requirements.

For a candidate selected for verification, the agent acquires a $1024\times1024$ observation $I_t^{H}$ at the same camera position, orientation, and field of view. Its normalized detection box $b_t$ is mapped to high-resolution pixels and padded on each side by $\rho=0.15$ of the corresponding box dimension to retain nearby context. We construct a square crop $B_t$ using the longer padded dimension, capped at the image size and shifted inward as needed to fit within the image boundaries. Resizing this square preserves object proportions and produces the local observation:
\begin{equation}
I_t^{C}=\operatorname{Resize}_{256\times256}\left(\operatorname{Crop}(I_t^{H},B_t)\right).
\end{equation}

To provide a consistent basis for semantic verification, we parse the target specification once before navigation and cache
$\mathcal{P}_g=\mathcal{P}_g^{\mathrm{cls}}\cup
\mathcal{P}_g^{\mathrm{attr}}\cup
\mathcal{P}_g^{\mathrm{rel}}$,
covering category, appearance attributes, and explicitly stated spatial relations. Each attribute specifies the object part, property, required values, and their logical operator. Each spatial relation identifies the target's required relation to a reference object. An empty relation set imposes no additional constraint.

Then, we utilize the frozen VLM $f_{\mathrm{dis}}$ to jointly evaluate the local evidence and global context against the cached requirements. It is formulated as follows:
\begin{equation}
(\mathbf{e}_t,\mathbf{r}_t)=f_{\mathrm{dis}}
\left(I_t^{C},I_t^{G},b_t,\mathcal{P}_g\right).
\end{equation}
The crop supports inspection of appearance details, while the global observation supplies the context needed to assess spatial relations. In a single inference call, the verifier returns structured judgments for the category and each required attribute and relation. Each judgment consists of a state $e_{t,k}\in\{-1,0,1\}$ and a visual explanation $r_{t,k}$, where the states denote contradiction, insufficient evidence, and support, respectively. All judgments refer to the same boxed candidate, and attributes with multiple values are evaluated according to their specified logical operators.

After checking the completeness and validity of the response, the controller accepts a candidate only when every required condition is supported. The expression is given by:
\begin{equation}
d_t=
\begin{cases}
\mathrm{accept}, & e_{t,k}=1 \quad \forall p_k\in\mathcal{P}_g,\\
\mathrm{ignore}, & \mathrm{otherwise}.
\end{cases}
\end{equation}
Accepted candidates proceed to approach and task verification. Conflicting, unresolved, or invalid assessments cause the agent to ignore the current candidate and continue searching. The verification states and visual explanations are retained in the decision record.

\subsection{Active Task Verification}
Active task verification assesses whether the UAV has reached the intended target and selects the next action using geometric proximity and visual identity evidence. It is invoked whenever the current candidate passes disambiguation, allowing the agent to reassess completion throughout approach.

For the candidate box $b_t$, we estimate distance from the depth observation aligned with the regular front view. Let $\Omega_t$ contain valid depth pixels within the central half-width and half-height of $b_t$. Each pixel $\mathbf{u}=(u,v)$ is back-projected into the navigation frame:
\begin{equation}
\mathbf{q}_t(\mathbf{u})
=
\mathbf{R}_t
\left[
D_t(\mathbf{u})\mathbf{K}^{-1}
\begin{pmatrix}u\\v\\1\end{pmatrix}
\right]
+\mathbf{t}_t,
\end{equation}
where $D_t$ is optical-axis depth, $\mathbf{K}$ is the intrinsic matrix, and $(\mathbf{R}_t,\mathbf{t}_t)$ transforms optical camera coordinates into the navigation frame, accounting for the simulator's axis convention. We obtain a representative surface position and its three-dimensional distance from the UAV:
\begin{equation}
\hat{\mathbf{q}}_t
=
\operatorname{median}_{\mathbf{u}\in\Omega_t}
\mathbf{q}_t(\mathbf{u}),
\qquad
\hat{d}_t
=
\left\|\hat{\mathbf{q}}_t-\mathbf{p}_t\right\|_2,
\end{equation}
where the median operates coordinate-wise and $\mathbf{p}_t$ is the UAV position. The estimate accounts for altitude differences and camera mounting offset, and is valid when $|\Omega_t|\geq n_{\min}$.

The first accepted candidate supplies a fixed reference comprising its local crop $I_{\mathrm{ref}}^{C}$ and global observation $I_{\mathrm{ref}}^{G}$. Subsequent observations are compared against this reference using instance-specific appearance and surrounding context, allowing changes in scale and viewpoint. The current crop $I_t^{C}$ is reused from candidate disambiguation. Together with the cached requirements $\mathcal{P}_g$, numerical distance evidence $\boldsymbol{\xi}_t$, and navigation context $\mathcal{H}_t$, these observations are provided to the frozen VLM in one inference call. This operation can be expressed as:
\begin{equation}
\begin{aligned}
&(m_t,s_t,\tilde{a}_t,r_t) \\
&\quad = f_{\mathrm{ver}}\bigl(I_{\mathrm{ref}}^{C},I_{\mathrm{ref}}^{G},I_t^{C},I_t^{G},
                         b_t,\mathcal{P}_g,\boldsymbol{\xi}_t,\mathcal{H}_t\bigr).
\end{aligned}
\end{equation}
The output contains an identity state $m_t\in\{-1,0,1\}$, denoting conflict, insufficient evidence, or a supported match, together with a task state $s_t$, an action proposal $\tilde{a}_t$, and a visual explanation $r_t$. The task state is \texttt{completed}, \texttt{approaching}, \texttt{uncertain}, or \texttt{searching}.

For a semantically accepted candidate and a valid verification response, the controller confirms completion when
\begin{equation}
v_t
=
\mathbb{I}\!\left[|\Omega_t|\geq n_{\min}\right]
\mathbb{I}\!\left[\hat{d}_t\leq\epsilon-\delta\right]
\mathbb{I}\!\left[m_t=1\right],
\end{equation}
where $\epsilon$ is the task success threshold and $\delta$ is a conservative margin. Invalid responses or distance estimates set $v_t=0$. The controller issues \texttt{Stop} when $v_t=1$ and otherwise uses a valid nonterminal action from the verifier for further approach or observation. Identity conflict releases the reference and restores the navigation action. Invalid outputs and unsupported \texttt{Stop} proposals also fall back to the navigation action.

To limit unresolved associations, the controller counts consecutive steps with uncertain identity, insufficient depth, invalid output, or no accepted candidate. A supported identity match with valid depth resets the counter. Reaching the limit $K$ releases the reference and returns the agent to search. Verification outcomes and visual explanations are retained for subsequent decisions.

\subsection{Coordinated Dual-Memory Mechanism}
Navigation under partial observability requires both recent decision context and evidence accumulated throughout exploration. We therefore maintain complementary short- and long-term memories within each navigation episode. Short-term memory supports immediate action selection, while long-term memory preserves useful records beyond the recent observation window.

\noindent\textbf{Short-term memory.}
We maintain a sliding window of the most recent $K$ steps:
\begin{equation}
\mathcal{M}_t^{S}
=
\left\{
(o_i,\mathbf{p}_i,a_i,\iota_i,f_i)
\right\}_{i=\max(0,t-K)}^{t-1},
\end{equation}
where $o_i$ denotes the observation, $\mathbf{p}_i$ the UAV position, $a_i$ the executed action, $\iota_i$ the navigation intent, and $f_i$ the execution feedback. Feedback records the observed outcome of an action, such as changes in target visibility, candidate status, or distance to the accepted target. These records provide context for assessing whether recent actions advance the current objective and whether another viewpoint adjustment is needed. The window is updated after each action, with the oldest record removed when its capacity is exceeded.

\noindent\textbf{Long-term memory.}
Long-term memory retains exploration history and candidate-related evidence throughout the episode:
\begin{equation}
\mathcal{M}_t^{L}
=
\left\{
\mathcal{H}_t,\mathcal{C}_t
\right\},
\end{equation}
where $\mathcal{H}_t$ stores visited positions, viewing directions, executed actions, and selected observations, and $\mathcal{C}_t$ stores candidate records. Each candidate record contains its estimated location when available, associated images, verification outcome, and supporting evidence. For an accepted candidate, its initial global observation and local crop are retained as a fixed reference for subsequent identity matching. Conflicting and insufficient evidence are recorded separately, so an inconclusive inspection is not treated as proof that an object violates the target description. Records are stored as structured metadata linked to image files, preserving visual evidence without embedding the complete observation history in every model input.

\noindent\textbf{Memory-guided decisions.}
At each step, we retrieve relevant historical records using the current position, candidate association, and navigation intent. This process is defined as:
\begin{equation}
\mathcal{R}_t
=
\operatorname{Retrieve}
\left(
\mathcal{M}_t^{L};
\mathbf{p}_t,b_t,\iota_t
\right).
\end{equation}
The retrieved records are combined with short-term context and the current observation to inform the active perception modules. Recent action outcomes support view optimization, previous candidate assessments inform disambiguation, and the fixed target reference supports task verification. Spatial proximity is used to retrieve potentially related records rather than establish object identity, which remains subject to visual verification. After action execution, new observations and feedback update short-term memory, while exploration and candidate records are added to long-term memory. This design preserves immediate decision context and accumulated search evidence while limiting the history supplied to each reasoning step.


\section{Experiments}
In this section, we evaluate the proposed method on a typical benchmark to assess its effectiveness in open-world aerial object-goal navigation. We first introduce the experiment setting, followed by quantitative and visual comparisons with state-of-the-art methods. We then present ablation studies and qualitative analyses to examine the contributions of individual components and characterize the resulting navigation behavior. 
\subsection{Experiment Settings} 
\subsubsection{Environment and Dataset} We conduct our experiments using the simulation environment and dataset provided by UAV-ON~\citep{xiao2025uav}, a benchmark for aerial object-goal navigation built on Unreal Engine (UE)\footnote{%
\hypersetup{urlcolor=black}\url{https://www.unrealengine.com/}} and Microsoft AirSim\footnote{%
  \hypersetup{urlcolor=black}\url{https://github.com/microsoft/AirSim}}. The benchmark comprises 14 high-fidelity outdoor environments spanning urban, natural, and mixed-use settings, with 1,270 annotated target objects. Each target is specified by a semantic instruction describing its category, approximate size, and visual attributes. The dataset contains 10,000 training episodes across 10 environments and 1,000 test episodes covering both seen and unseen environments and object categories. The numbers of test episodes with small, medium, and large objects are 629, 210, and 161, respectively. 
  Since our method is training-free, we use only the 1,000 test episodes and their corresponding UE environments in our experiments.

\subsubsection{Evaluation Metrics} We evaluate navigation performance using three metrics following \citet{zhou2026memory}: Success Rate (SR), Oracle Success Rate (OSR), and Success weighted by Path Length (SPL). Let \(N\) denote the number of evaluation episodes and \(\tau\) the predefined success-distance threshold.

\begin{itemize}
\item \textbf{Success Rate (SR).}
SR measures the proportion of episodes in which the agent executes the \texttt{Stop} action within the success region. Let $a_i^{\mathrm{final}}$ denote the final action and $d_i^{\mathrm{final}}$ the 3D Euclidean distance from the final position to the goal in episode $i$. The success indicator $S_i$ and SR are defined as:
\begin{equation}
S_i = \mathbb{I}\left[
a_i^{\mathrm{final}} = \texttt{Stop}
\;\land\;
d_i^{\mathrm{final}} \leq \tau
\right],
\label{eq:success_indicator}
\end{equation}
\begin{equation}
\mathrm{SR} = \frac{1}{N}\sum_{i=1}^{N} S_i,
\label{eq:sr}
\end{equation}
where $\mathbb{I}[\cdot]$ denotes the indicator function.

\item \textbf{Oracle Success Rate (OSR).}
OSR measures the proportion of episodes in which the agent comes within the success threshold $\tau$ of the goal at any point along its trajectory, regardless of its final stopping position. Let $d_{i,t}$ denote the distance from the agent to the goal at time step $t$ in episode $i$. OSR is defined as:
\begin{equation}
\mathrm{OSR} = \frac{1}{N}\sum_{i=1}^{N}
\mathbb{I}\left[\min_t d_{i,t} \leq \tau\right].
\label{eq:osr}
\end{equation}
OSR evaluates the agent's ability to reach the goal vicinity without requiring an accurate stopping decision.


\item \textbf{Success weighted by Path Length (SPL).} SPL jointly evaluates navigation success and path efficiency. Let \(l_i\) denote the shortest collision-free path length from the initial position to the goal, computed using A* on a three-dimensional occupancy grid, and let \(p_i\) denote the cumulative length of the agent's executed three-dimensional trajectory in episode \(i\). SPL is defined as:
\begin{equation}
\mathrm{SPL}=\frac{1}{N}\sum_{i=1}^{N}
S_i\frac{l_i}{\max(l_i,p_i)}.
\label{eq:spl}
\end{equation}
A higher SPL indicates that the agent reaches the goal more successfully and follows more efficient paths.
\end{itemize}

All three metrics are reported as percentages ranging from 0\% to 100\%, with higher values indicating better performance.

\begin{figure}[tbp]
\centering
\includegraphics[width=0.98\linewidth]{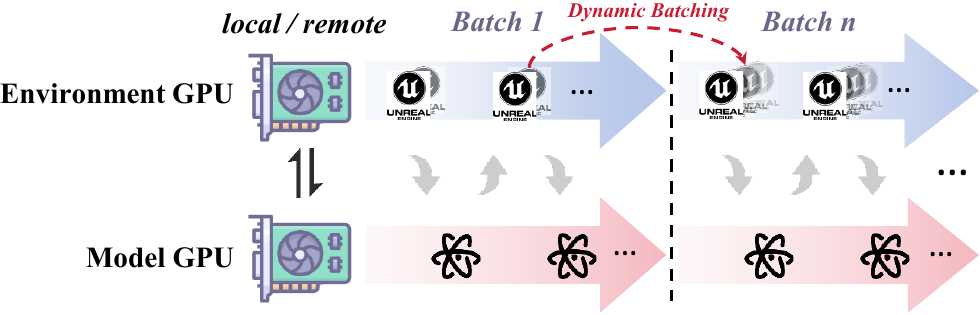}
\caption{\textbf{Dynamic Batching Strategy.} In our experiments, the UE simulation environments and models run on separate GPUs. As GPU memory requirements vary across simulation environments, a fixed batch size may underutilize available GPU memory. We therefore dynamically adjust the batch size to improve GPU utilization and runtime efficiency.}
\label{fig_gpu}
\end{figure}

\begin{table*}[tp]
\centering
\caption{Performance comparison with training-based and training-free methods on UAV-ON across target object sizes. Our training-free method achieves the highest SR and OSR across all size categories and the best overall performance. All metrics are reported in percent; higher values indicate better performance.}
\label{tab:uav_on}
\small
\setlength{\tabcolsep}{2pt}
\renewcommand{\arraystretch}{1.2}
\resizebox{\textwidth}{!}{%
\begin{tabular}{@{}l c ccc ccc ccc ccc@{}}
\toprule
\multirow{2}{*}[-3pt]{\textbf{Method}}
& \multirow{2}{*}[-3pt]{\textbf{Pub'year}}
& \multicolumn{3}{c}{\textbf{Small}}
& \multicolumn{3}{c}{\textbf{Medium}}
& \multicolumn{3}{c}{\textbf{Large}}
& \multicolumn{3}{c}{\textbf{Total}} \\
\cmidrule(lr){3-5}
\cmidrule(lr){6-8}
\cmidrule(lr){9-11}
\cmidrule(lr){12-14}
& & SR$\uparrow$ & OSR$\uparrow$ & SPL$\uparrow$
& SR$\uparrow$ & OSR$\uparrow$ & SPL$\uparrow$
& SR$\uparrow$ & OSR$\uparrow$ & SPL$\uparrow$
& SR$\uparrow$ & OSR$\uparrow$ & SPL$\uparrow$ \\
\midrule
\rowcolor{gray!15} 
\multicolumn{14}{c}{\textit{\textbf{Training-based Methods}}} \\
\midrule
AerialVLN~\citep{liu2023aerialvln} & ICCV~2023 & 4.13 & 19.87 & 4.01 & 4.76 & 17.62 & 4.29 & 1.86 & 19.25 & 1.86 & 3.9 & 19.30 & 3.72 \\
NaVid~\citep{zhang2024navid} & RSS~2024 & 10.02 & 29.55 & 4.41 & 11.43 & 26.44 & 5.95 & 17.39 & 30.73 & \textbf{15.03} & 11.50 & 29.10 & 6.44 \\
OpenFly~\citep{gao2026openfly} & ICLR~2026 & 12.40 & 26.23 & \underline{6.35} & 10.00 & 20.48 & 4.19 & 13.04 & 31.65 & 7.56 & 12.00 & 25.90 & 6.09 \\
APEX~\citep{zhang2026apex} & CVPR~2026 &- &-  &-  &-  &-  &-  &-  &-  &-  & 13.33 & 20.00 & \textbf{10.14} \\
OctMem-Agent~\citep{zhou2026memory} & CVPR~2026 & \underline{18.91} & \underline{29.57} & 6.03 & \underline{18.09} & {26.66} & 6.27 & \underline{23.60} & 31.67 & 7.80 & \underline{19.50} & \underline{29.30} & 6.37 \\
\midrule
\rowcolor{gray!15} 
\multicolumn{14}{c}{\textit{\textbf{Training-free Methods}}} \\
\midrule
Random & --- & 4.14 & 7.80 & 2.80 & 3.33 & 8.10 & 3.05 & 2.48 & 8.07 & 1.62 & 3.70 & 8.00 & 2.66 \\
CLIP-H~\citep{xiao2025uav} & ACM MM~2025 & 2.86 & 8.43 & 1.51 & 10.95 & 16.67 & 7.17 & 13.04 & 19.25 & 10.53 & 6.20 & 11.90 & 4.15 \\
AOA-V~\citep{xiao2025uav} & ACM MM~2025 & 2.86 & 25.44 & 0.54 & 5.71 & \underline{27.62} & 1.73 & 7.45 & 27.95 & 1.04 & 4.20 & 26.30 & 0.87 \\
AOA-F~\citep{xiao2025uav} & ACM MM~2025 & 4.45 & 16.38 & 1.61 & 10.48 & 17.62 & 6.36 & 14.29 & 21.74 & 10.66 & 7.30 & 17.50 & 4.06 \\
PRPSearcher~\citep{ji2026towards} & AAAI~2026 & 8.67 & 24.64 & 4.21 & 13.03 & 23.71 & \underline{7.34} & 17.50 & \underline{32.15} & 8.82 & 11.00 & 25.65 & 5.61 \\
\addlinespace[2pt]
\midrule
\addlinespace[2pt]
\rowcolor{lightblue} 
\textbf{Ours} & -
& \textbf{21.62} & \textbf{33.86} & \textbf{7.51}
& \textbf{20.48} & \textbf{28.57} & \textbf{8.63}
& \textbf{25.47} & \textbf{36.02} & \underline{13.58}
& \textbf{22.00} & \textbf{33.10} & \underline{8.72} \\
\bottomrule
\end{tabular}%
}
\end{table*}

\subsubsection{Implementation Details} 
We conduct all experiments on two NVIDIA A100 GPUs, each with 40 GB of memory. One GPU hosts multiple Unreal Engine environments concurrently, while the other is dedicated to model inference. To accommodate variation in GPU memory requirements across environments, we employ a dynamic batching strategy that adjusts the number of parallel episodes, as shown in Fig.~\ref{fig_gpu}.  This strategy first measures the GPU memory usage of a single environment by pre-launching a scenario, then estimates how many environments can fit in the current batch, thereby improving GPU utilization and parallel evaluation throughput.

We use frozen Qwen3.5-9B~\citep{qwen3.5} with $256\times256$ front-facing RGB inputs. Grounding DINO-Base performs category-conditioned detection on $768\times768$ observations at each step, with a confidence threshold of $0.30$. Candidate inspection uses on-demand $1024\times1024$ captures, a padding ratio of $0.15$, and square crops resized to $256\times256$. Horizontal and vertical movements use fixed steps of $5\,\mathrm{m}$ and $2\,\mathrm{m}$, respectively, while yaw rotations use $15^\circ$ increments. Short-term memory retains the latest six steps, while long-term memory persists throughout each episode.

\subsubsection{Comparison Methods} We compare our method with representative baselines and state-of-the-art training-based and training-free methods:

\noindent\textbf{Training-based methods.}
\begin{itemize}
    \item \textbf{AerialVLN}~\citep{liu2023aerialvln}: A navigation model based on cross-modal alignment for instruction-following aerial VLN.
    \item \textbf{NaVid}~\citep{zhang2024navid}: A video-based VLM that predicts navigation actions from visual history and language instructions.
    \item \textbf{OpenFly}~\citep{gao2026openfly}: A keyframe-aware navigation model that predicts flight actions from language instructions, current observations, and
    historical keyframes.
    \item \textbf{APEX}~\citep{zhang2026apex}: A hierarchical framework that maintains 3D attraction, exploration, and obstacle maps and uses a
    PPO-trained policy to generate navigation actions.
    \item \textbf{OctMem-Agent}~\citep{zhou2026memory}: A memory-augmented agent that aggregates RGB-D observations into an adaptive octree and queries task-relevant information for navigation.
\end{itemize}

\noindent\textbf{Training-free methods.}
\begin{itemize}
    \item \textbf{Random}: An agent that randomly selects actions with fixed translation and rotation steps. The Stop action is disabled for the first 10 steps.
    \item \textbf{CLIP-H}~\citep{xiao2025uav}: A heuristic that matches the target description against four directional views using CLIP. It stops when the similarity exceeds a threshold and otherwise moves toward the best-matching view.
    \item \textbf{AOA-F and AOA-V}~\citep{xiao2025uav}: Zero-shot LLM-based agents that predict actions from four-view RGB-D observations, target
    attributes, and recent poses. AOA-F uses fixed action magnitudes, whereas AOA-V predicts continuous magnitudes.
    \item \textbf{PRPSearcher}~\citep{ji2026towards}: An MLLM-based agent that combines semantic, cognitive, and uncertainty maps for target reasoning and exploration.
\end{itemize}

\begin{figure*}[tp]
\centering
\includegraphics[width=1.0\textwidth]{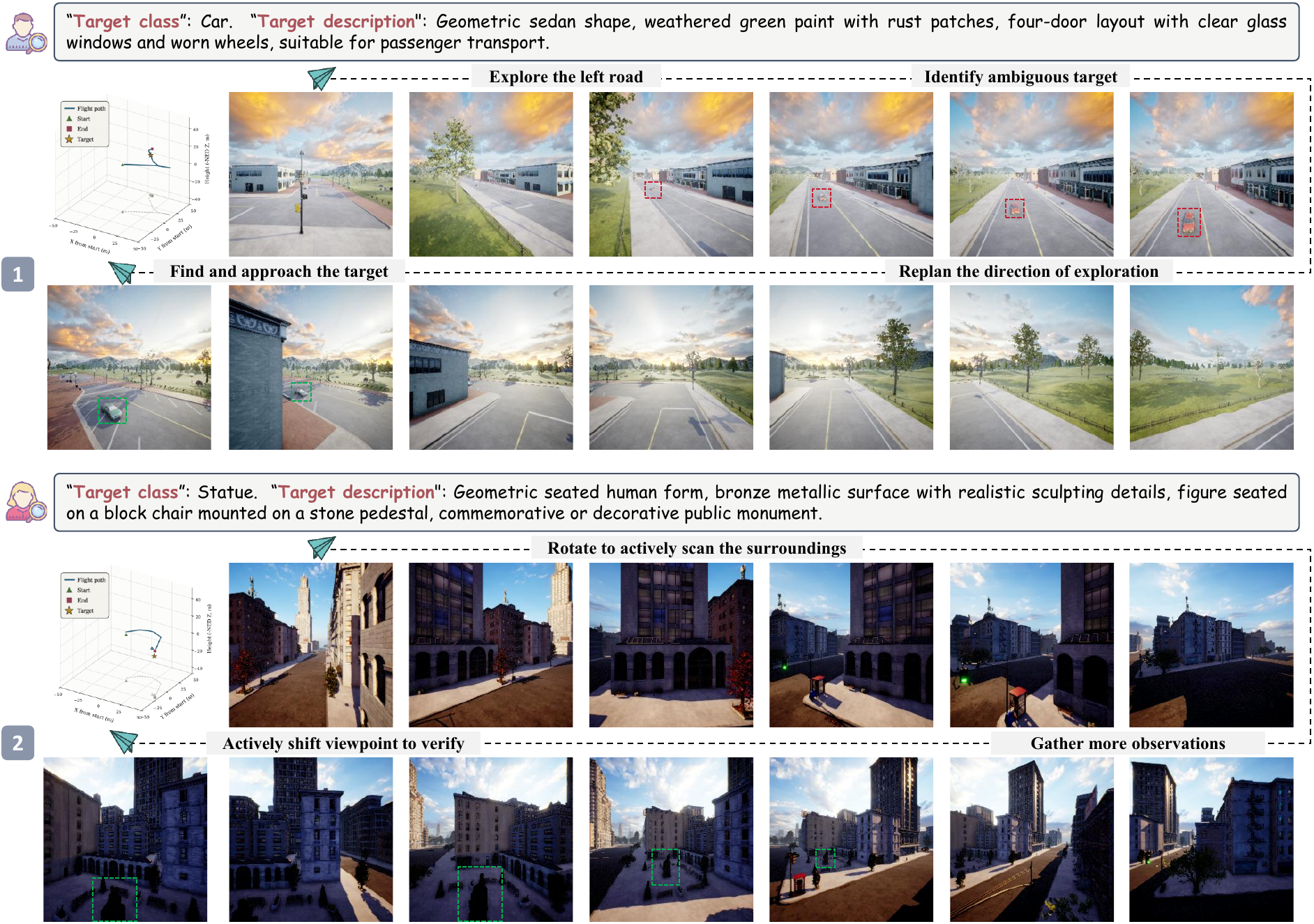}
\caption{Some representative visualization results of the proposed method. (1) The agent explores the left road and replans its exploration direction upon encountering an ambiguous candidate, eventually locating and approaching the target car. (2) The agent actively scans the surroundings and gathers additional observations, then changes its viewpoint to verify the target statue. Dashed arrows indicate the sequence of observations.}
\label{fig_vis}
\end{figure*}

\subsection{Results and Analysis}

\subsubsection{Quantitative results}
Table~\ref{tab:uav_on} compares A$^{3}$-Nav with training-based and training-free methods on UAV-ON across different target object sizes. Our method achieves the highest overall SR and OSR of 22.00\% and 33.10\%, respectively, together with the second-highest overall SPL of 8.72\%. These results demonstrate competitive performance against both groups of baselines without task-specific training. Compared with OctMem-Agent, the strongest baseline in overall SR, A$^{3}$-Nav improves SR by 2.50 percentage points, corresponding to a relative gain of 12.8\%. Among the evaluated training-free methods, PRPSearcher achieves the highest baseline SR of 11.00\%. A$^{3}$-Nav doubles this success rate while improving OSR and SPL by 7.45 and 3.11 percentage points, respectively. The improvements in both SR and OSR indicate stronger performance in reaching targets and completing navigation tasks. The advantage extends across target sizes. A$^{3}$-Nav achieves the highest SR and OSR for small, medium, and large objects, with SR improvements of 2.71, 2.39, and 1.87 percentage points over OctMem-Agent, respectively. For small targets, our method achieves an SR of 21.62\% and an OSR of 33.86\%, indicating its effectiveness when target discovery and recognition are particularly challenging. It also achieves the highest SPL for small and medium targets and ranks second for large targets and overall. These results show that improved navigation success is accompanied by competitive path efficiency.

\begin{table*}[tp]
    \centering
    \small
    \caption{Comparison of generalization performance on the seen and unseen environment splits of UAV-ON.  The best result in each column is highlighted in bold.}
    \label{tab:generalization}

    \renewcommand{\arraystretch}{1.2}
    \setlength{\tabcolsep}{4pt}

    \begin{tabularx}{0.8\textwidth}{
        l *{6}{>{\raggedleft\arraybackslash}X}
    }
        \toprule
        \multirow{2}{*}{\textbf{Method}}
        & \multicolumn{3}{c}{\textbf{Seen}}
        & \multicolumn{3}{c}{\textbf{Unseen}} \\
        \cmidrule(lr){2-4}
        \cmidrule(lr){5-7}
        & SR$\uparrow$ & OSR$\uparrow$ & SPL$\uparrow$
        & SR$\uparrow$ & OSR$\uparrow$ & SPL$\uparrow$ \\
        \midrule

        AOA-F~\citep{xiao2025uav}
        & 7.87\% & 17.98\% & 4.21\%
        & 6.45\% & 16.09\% & 3.98\% \\

        AerialVLN~\citep{liu2023aerialvln}
        & 4.55\% & 16.84\% & 4.24\%
        & 3.51\% & 20.77\% & 3.41\% \\

        NaVid~\citep{zhang2024navid}
        & 14.17\% & 30.08\% & 7.19\%
        & 10.70\% & 28.51\% & 5.99\% \\

        APEX~\citep{zhang2026apex}
        & 12.36\% & 19.10\% & \textbf{9.13\%}
        & 16.13\% & 22.58\% & \textbf{13.03\%} \\

        OctMem-Agent~\citep{zhou2026memory}
        & 22.72\% & 30.48\% & 8.40\%
        & 17.57\% & 28.59\% & 5.15\% \\

        \midrule
        \rowcolor{lightblue}
        \textbf{Ours}
        & \textbf{23.26\%} & \textbf{33.16\%} & 8.43\%
        & \textbf{21.25\%} & \textbf{33.07\%} & 8.89\% \\
        \bottomrule
    \end{tabularx}
\end{table*}

\subsubsection{Generalization study}
Table~\ref{tab:generalization} compares navigation performance on the seen and unseen splits. On the unseen split, A$^{3}$-Nav achieves the highest SR (21.25\%) and OSR (33.07\%) among the evaluated methods. It outperforms OctMem-Agent by 3.68 percentage points in SR and 4.48 percentage points in OSR, corresponding to a relative SR improvement of 20.9\%. Its SPL of 8.89\% exceeds that of OctMem-Agent (5.15\%) by 3.74 percentage points and ranks second behind APEX (13.03\%). On the seen split, our method also achieves the highest SR (23.26\%) and OSR (33.16\%), while its SPL of 8.43\% ranks second behind APEX (9.13\%). From the seen to the unseen split, SR decreases by 2.01 percentage points, OSR remains nearly unchanged with a decrease of 0.09 percentage points, and SPL increases by 0.46 percentage points. These results indicate that A$^{3}$-Nav maintains strong navigation success across both splits without task-specific training.

\subsubsection{Visualization results}  Fig.~\ref{fig_vis} presents two representative navigation episodes illustrating how A$^{3}$-Nav actively acquires visual evidence to guide target search and verification. In the first episode, the agent initially explores the road to its left and detects a candidate that is subsequently rejected because its visual attributes do not match the target description. It subsequently replans its exploration direction and continues searching, eventually locating and approaching the target car. This example illustrates how the agent redirects exploration after rejecting a candidate that does not match the target description. In the second episode, the agent actively rotates to scan the urban surroundings and gathers additional observations while searching for the target statue. After locating a potential target, it deliberately changes its viewpoint to obtain further visual evidence for verification. Together, these examples illustrate the complementary roles of active view optimization, candidate disambiguation, and task verification: the agent adjusts both its exploration direction and observation viewpoint according to the available evidence, supporting the progression from broad environmental search to target identification and verification.

\subsection{Ablation Studies}
\label{sec:ablation}

We conduct ablation studies to evaluate the contributions of hierarchical active perception and the coordinated dual-memory mechanism. For active perception, we remove each layer individually while retaining both memory components. For memory, we disable short-term memory, long-term memory, or both while keeping all three active perception layers enabled. All variants use the same evaluation episodes, initial states, frozen backbone, and action budgets, with components outside the ablated module unchanged. Tables~\ref{tab:module_ablation} and~\ref{tab:memory_ablation} summarize the quantitative results, while Figs.~\ref{fig_l1}--\ref{fig_l3} illustrate the behaviors of the three active perception layers.

\begin{table}[tbp]
    \centering
    \caption{Ablation study of the three active perception strategies. L1, L2 and L3 denote Active view optimization, Active candidate disambiguation and Active task verification, respectively.}
    \label{tab:module_ablation}
    \renewcommand{\arraystretch}{1.3}
    \setlength{\tabcolsep}{4pt}
    \small
    \begin{tabularx}{\linewidth}{@{}>{\raggedright\arraybackslash}Xrrr@{}}
        \toprule
        Configuration & SR$\uparrow$ & OSR$\uparrow$ & SPL$\uparrow$ \\
        \midrule
        w/o L1
        & 16.30\% & 27.60\% & 8.42\% \\
        w/o L2
        & 15.10\% & 28.70\% & 7.01\% \\
        w/o L3
        & 18.20\% & 31.90\% & 7.86\% \\
        \midrule
        \rowcolor{lightblue}
        {Full Model}
        & {22.00\%} & {33.10\%} & {8.72\%} \\
        \bottomrule
    \end{tabularx}
\end{table}

\subsubsection{Active view optimization} 
\begin{figure}[tbp]
\centering
\includegraphics[width=\linewidth]{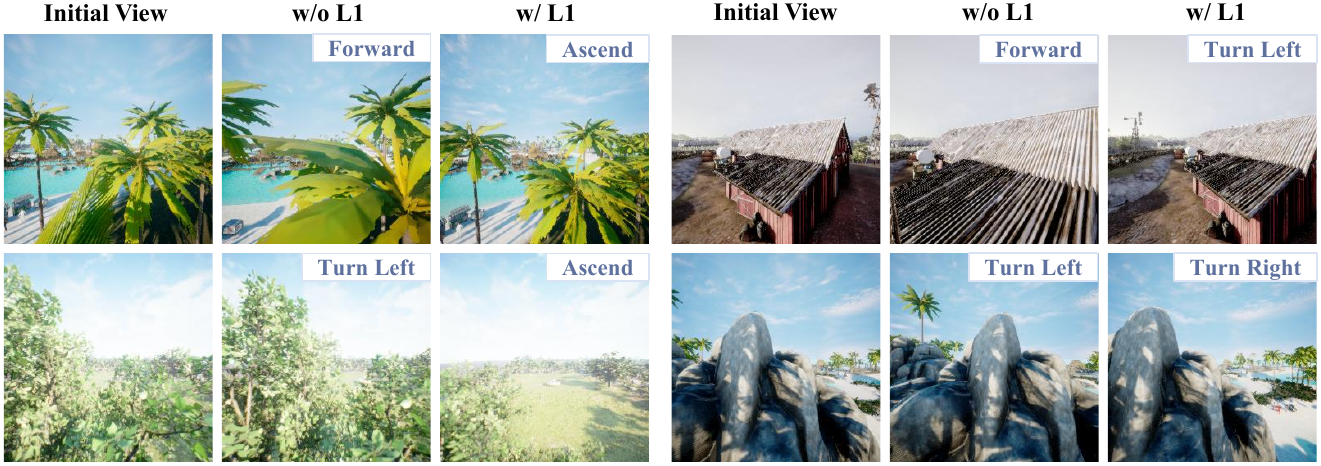}
\caption{Qualitative examples of active view optimization (L1). Each triplet shows the initial view and the views obtained from the same pose after one action without and with L1, respectively. L1 selects altitude or yaw adjustments to improve visibility around foreground obstacles.}
\label{fig_l1}
\end{figure}

We disable the dedicated viewpoint review and adjustment process while retaining the navigation agent's nominal actions, including translations, rotations, and altitude changes. As shown in Table~\ref{tab:module_ablation}, removing this layer reduces SR from 22.00\% to 16.30\% and OSR from 33.10\% to 27.60\%, while SPL decreases from 8.72\% to 8.42\%. The 5.50-percentage-point reduction in OSR is the largest among the three ablations, suggesting that view optimization contributes particularly to target discovery during exploration. Fig.~\ref{fig_l1} illustrates this role through comparisons starting from the same pose. In the foliage examples, ascending exposes more of the scene beyond nearby vegetation, whereas the nominal actions leave much of the view obstructed. In the building and rock examples, yaw adjustments reveal adjacent regions that are less visible after the nominal action. These comparisons illustrate how selecting actions for their expected visual benefit can improve the observations available for subsequent search decisions.

\subsubsection{Active candidate disambiguation} 
\begin{figure}[tbp]
\centering
\includegraphics[width=0.97\linewidth]{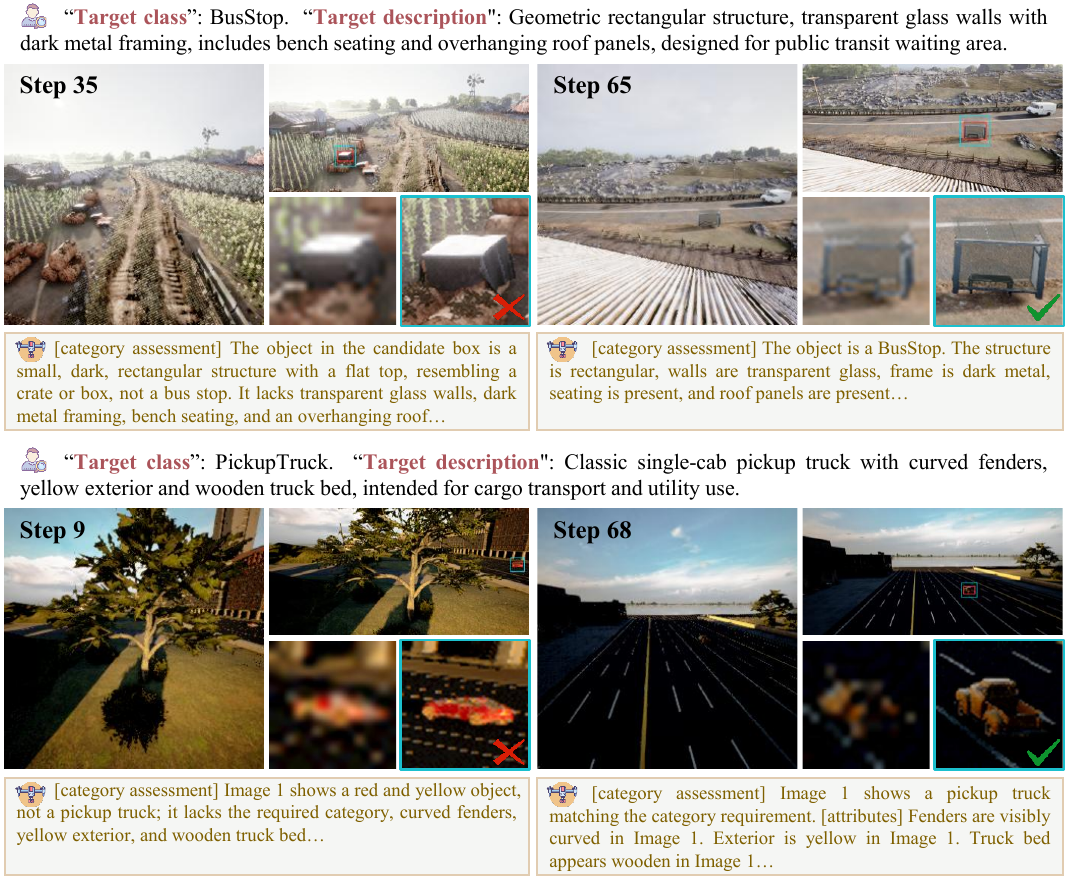}
\caption{Qualitative examples of active candidate disambiguation (L2). Each group shows the current view (left), the annotated scene (upper right), and low- and high-resolution crops (lower right, left to right). Red and cyan boxes denote the detection and square crop regions, respectively. Checks and crosses indicate accepted and rejected candidates.}
\label{fig_l2}
\end{figure}

We bypass the dedicated requirement-based candidate assessment and pass Grounding DINO proposals directly to task verification. The observations required by the remaining verification stage are retained. This ablation reduces SR to 15.10\% and SPL to 7.01\%, corresponding to decreases of 6.90 and 1.71 percentage points, respectively, the largest reductions in these two metrics. OSR also decreases to 28.70\%. These results indicate the importance of assessing whether a detected candidate satisfies the target description before committing to it. Fig.~\ref{fig_l2} illustrates how detailed crops and global context support this assessment: candidates whose category or appearance conflicts with the description are rejected, whereas those with supporting visual evidence are accepted. The paired crops show the additional appearance detail obtained through on-demand high-resolution capture, which supports focused inspection beyond category-level localization.

\subsubsection{Active task verification} 
\begin{figure}[tbp]
\centering
\includegraphics[width=\linewidth]{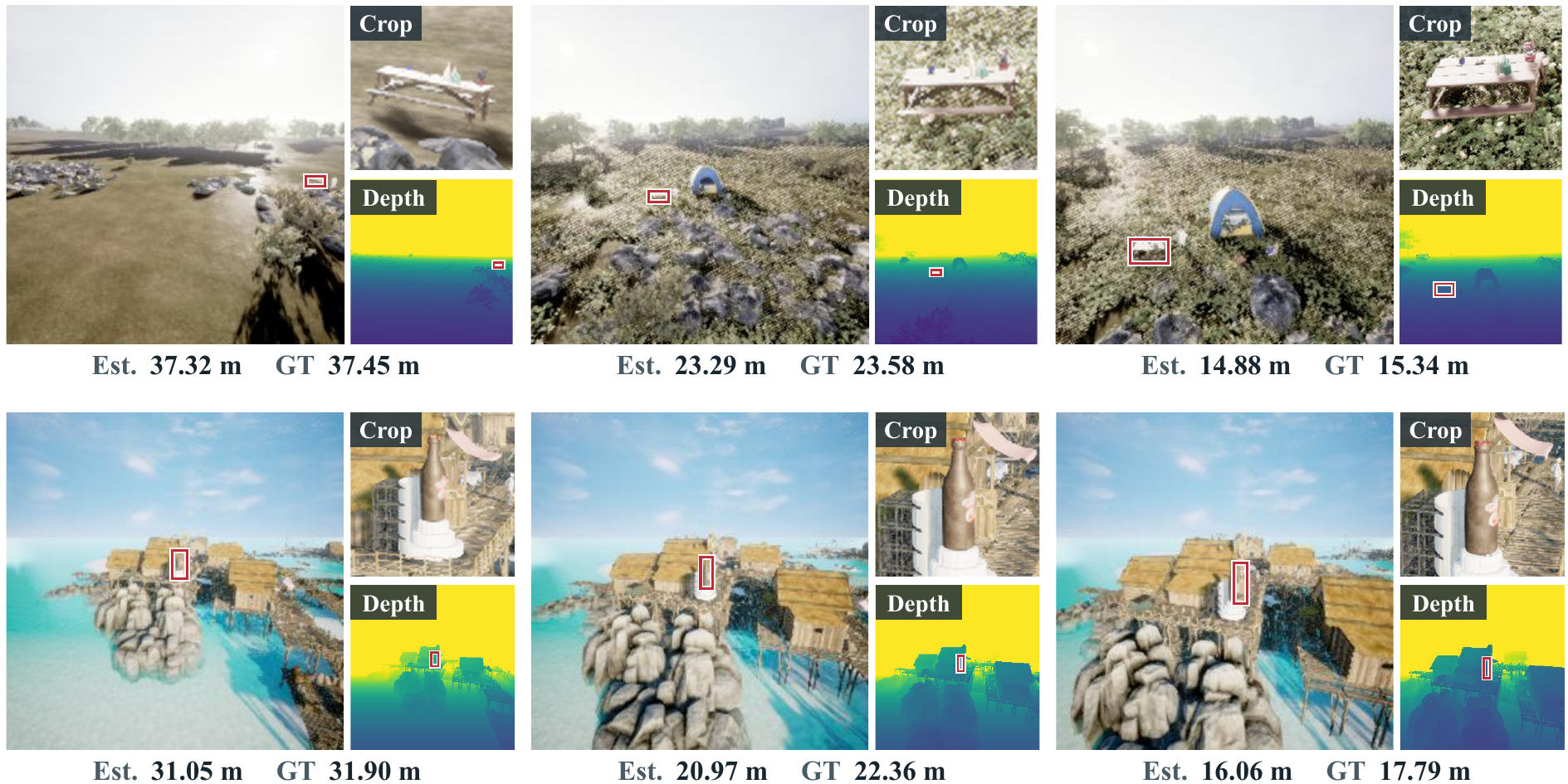}
\caption{Qualitative examples of active task verification (L3), illustrating distance assessment during approach. Each group shows the current view (left), the candidate crop (upper right), and the aligned depth map (lower right). Estimated (Est.) and ground-truth (GT) distances are reported below.}
\label{fig_l3}
\end{figure}

We remove the joint verification of cross-observation identity and geometric proximity, allowing a semantically accepted candidate's action proposal to determine further approach or termination. Removing this layer reduces SR from 22.00\% to 18.20\% and SPL from 8.72\% to 7.86\%, while OSR decreases more modestly, from 33.10\% to 31.90\%. The larger reduction in SR than in OSR is consistent with the role of task verification in converting target-reaching opportunities into successful completion. Fig.~\ref{fig_l3} illustrates distance assessment during approach. For the picnic table, the estimated distance decreases from 37.32\,m to 23.29\,m and then 14.88\,m, compared with ground-truth distances of 37.45\,m, 23.58\,m, and 15.34\,m. The second example exhibits a similar progression, with estimated distances decreasing from 31.05\,m to 20.97\,m and then 16.06\,m. In both sequences, only the final observation satisfies the 18\,m distance condition for stopping. These examples illustrate how geometric evidence distinguishes recognizing a target from reaching it; termination additionally requires a supported identity match.

\begin{table}[tbp]
    \centering
    \caption{Ablation studies of the coordinated dual-memory mechanism}
    \label{tab:memory_ablation}

    \small
    \renewcommand{\arraystretch}{1.15}
    \setlength{\tabcolsep}{3pt}

    \begin{tabularx}{\linewidth}{
        cc *{3}{>{\raggedleft\arraybackslash}X}
    }
        \toprule
        \multicolumn{2}{c}{Memory}
        & \multirow{2}{*}{SR$\uparrow$}
        & \multirow{2}{*}{OSR$\uparrow$}
        & \multirow{2}{*}{SPL$\uparrow$} \\
        \cmidrule(lr){1-2}
        Short-term & Long-term & & & \\
        \midrule

        \ding{55} & \ding{55}
        & 5.30\% & 6.90\% & 5.22\% \\

        $\checkmark$ & \ding{55}
        & 17.30\% & 29.20\% & 7.64\% \\

        \ding{55} & $\checkmark$
        & 19.60\% & 30.70\% & 8.15\% \\

        \midrule
        \rowcolor{lightblue}
        $\checkmark$ & $\checkmark$
        & 22.00\% & 33.10\% & 8.72\% \\
        \bottomrule
    \end{tabularx}
\end{table}

\subsubsection{Coordinated dual-memory mechanism} Table~\ref{tab:memory_ablation} examines the individual and combined contributions of short- and long-term memory. Without either component, SR and OSR fall to 5.30\% and 6.90\%, respectively, indicating a strong dependence on historical information beyond the current observation. Short-term memory alone raises SR to 17.30\%, while long-term memory alone achieves 19.60\%. The stronger performance of long-term memory is consistent with the value of retaining exploration history and candidate locations beyond the recent observation window.

Combining both components further improves SR, OSR, and SPL to 22.00\%, 33.10\%, and 8.72\%, respectively. Compared with long-term memory alone, adding short-term memory yields gains of 2.40 percentage points in both SR and OSR and 0.57 percentage points in SPL. Conversely, adding long-term memory to the short-term-only variant improves these metrics by 4.70, 3.90, and 1.08 percentage points. These results suggest that accumulated exploration records and recent decision context provide complementary information: long-term memory preserves earlier search experience, while short-term memory supports decisions informed by recent observations, navigation intent, and execution feedback.

\begin{figure}[tbp]
\centering
\includegraphics[width=\linewidth]{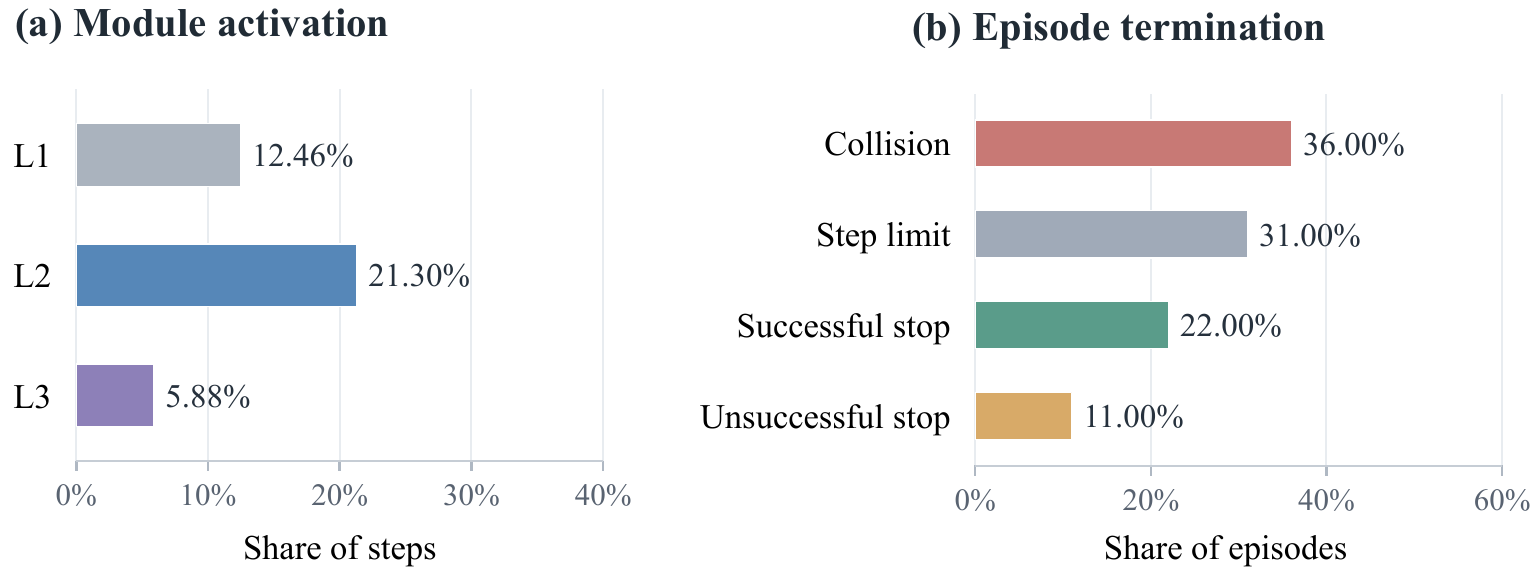}
\caption{Module activation and episode termination statistics. (a) Percentage of decision steps invoking each active perception layer. (b) Percentage of episodes ending in collision, step-limit exhaustion, successful stopping, or unsuccessful stopping.}
\label{fig_freq}
\end{figure}

\subsection{Module Activation and Episode Termination}
Fig.~\ref{fig_freq} summarizes the activation frequencies of the three active perception layers and the distribution of episode termination outcomes. L1, L2, and L3 are invoked in 12.46\%, 21.30\%, and 5.88\% of decision steps, respectively. Active candidate disambiguation is the most frequently activated layer, while active task verification is invoked less often because it follows candidate acceptance. These frequencies characterize how perceptual processing is distributed across navigation steps, although they do not directly measure computational cost. Regarding termination, 22.00\% of episodes end successfully, whereas 11.00\% terminate with an unsuccessful stop. Collisions and step-limit exhaustion account for 36.00\% and 31.00\% of episodes, respectively, making them the dominant termination outcomes. This distribution motivates further improvements in obstacle avoidance and search efficiency, while the remaining unsuccessful stops indicate that reliable completion assessment remains a challenge.


\section{Conclusions}
In this paper, we presented A$^{3}$-Nav, a training-free framework that integrates hierarchical active perception with a coordinated dual-memory mechanism for aerial object-goal navigation. Its three perception levels coordinate observation acquisition to improve visibility, resolve candidate ambiguity, and verify target identity and arrival before termination. Complementary memories retain recent decision context and accumulated search evidence to support navigation over extended horizons. Experiments on UAV-ON demonstrate that A$^{3}$-Nav achieves the highest overall SR and OSR among the evaluated training-free and training-based baselines, together with competitive SPL. These results support the value of acquiring decision-relevant evidence and retaining it throughout navigation. Future work will investigate deployment on physical UAVs and memory adaptation in dynamic environments.

\backmatter
\subsection*{Data availability}
The UAV-ON dataset used in this study is publicly available at
\url{https://huggingface.co/datasets/Kyaren/UAV-ON-dataset}.
The associated simulation environments and benchmark documentation
can be accessed through the official project repository at
\url{https://github.com/iLearn-Lab/ACMMM25-UAV_ON}.

\bibliography{references}
\end{document}